\pdfoutput=1

\documentclass[11pt]{article}

\usepackage[preprint]{EMNLP}

\usepackage{times}
\usepackage{latexsym}
\usepackage{amsmath}
\usepackage{booktabs}
\usepackage{amssymb}
\usepackage{xcolor}
\usepackage{array}
\usepackage{graphicx}
\usepackage{stfloats}
\usepackage{multirow}

\definecolor{stagnation}{HTML}{D9534F}
\definecolor{sweetspot}{HTML}{5CB85C}
\definecolor{higheff}{HTML}{428BCA}
\newcommand{\stagnant}[1]{\textbf{\textcolor{stagnation}{#1}}}
\newcommand{\target}[1]{\textbf{\textcolor{sweetspot}{#1}}}
\newcommand{\highefficiency}[1]{\textbf{\textcolor{higheff}{#1}}}

\usepackage[T1]{fontenc}

\usepackage[utf8]{inputenc}

\usepackage{microtype}

\usepackage{inconsolata}

\title{How Few Labels Suffice for Prompt Alignment? An SNR Analysis with Legal Domain Validation}

\author{Pan Du, Omar Bari \\
  Thomson Reuters Labs \\
  \texttt{\{pan.du, omar.bari\}@thomsonreuters.org}}

\begin{document}
\maketitle
\begin{abstract}
Improving an already-strong prompt is qualitatively harder than discovering one:
gains are subtle, headroom is limited, and labeled items are costly---especially
in specialised legal domains where failure cases require subject-matter expertise
to identify.
We address the question of \emph{how few labeled items suffice} for reliable
preference-based prompt alignment.
We propose \textbf{$\epsilon$-Pareto pair selection}, which admits a training
pair only when one prompt variant strictly dominates another on \emph{both}
$\text{F1}_\text{PASS}$ and $\text{F1}_\text{FAIL}$ simultaneously, eliminating
ambiguous pairs where one class gains at the other's expense.
We derive a closed-form signal-to-noise ratio~(SNR) for the resulting preference
signal and establish that $N{=}120$ balanced labeled items suffice for robust
alignment whenever the seed prompt is strong ($\text{F1}_\text{FAIL} \ge 0.59$),
providing a task-agnostic lower bound for practitioners---under the stated
assumptions of a balanced evaluation pool, $\epsilon{=}0.02$, and batch size
$B{=}48$.
A seq2seq reformulator (Qwen3-4B-Instruct) trained on these pairs via SimPO is
evaluated on a real-world legal citation mischaracterisation task, using an
SME-crafted seed prompt and a commercial LLM executor.
Starting from a strong SME-crafted baseline, our reformulated variants
improve Macro-F1 by $+7.6\%$ relative to the seed on average and $+14.8\%$ at
best, with $\text{F1}_\text{FAIL}$ improving by $+17.6\%$ at best---all trained
on $N{=}120$ items. Because the legal task is proprietary, we report relative
changes only.
Applying the reformulator on top of a GEPA-optimised prompt yields further gains,
confirming the method is complementary to existing automatic prompt optimisation
pipelines.
\end{abstract}

\section{Introduction}

Automatic prompt optimisation (APO) methods such as APE~\cite{zhou2023large},
OPRO~\cite{yang2023large}, and ProTeGi~\cite{pryzant2023automatic} improve
prompts by discovering new instructions through iterative search in discrete
space.
These approaches work well when the prompt is \emph{weak} and significant
headroom exists.
When the prompt is \emph{already strong}---crafted and refined by domain experts
through multiple rounds of annotation---the discrete-search paradigm faces a
structural ceiling: marginal improvements are small relative to evaluation noise,
and such methods offer no principled answer to how much labeled data is needed
before the training signal becomes reliable.

This data-efficiency question is especially acute in specialised legal domains.
A prompt for identifying mischaracterised citations in LLM-generated legal
responses can only be evaluated by SMEs with both deep legal knowledge and
source-document familiarity.
The failure cases that matter most are rare and subtle, particularly once the
prompt and the underlying LLM are already strong.
Collecting even $O(100)$ high-quality labeled items is costly, making it
critical to know \emph{in advance} whether that investment is sufficient.

We argue that improving a strong prompt is not a capability-discovery problem
but a \emph{preference alignment} problem: even semantically equivalent
reformulations of the same instruction shift the executor's token-probability
landscape in ways invisible to humans but consequential for downstream task
performance.
A seq2seq reformulator trained on preference pairs derived from task feedback can
learn this mapping in a single forward pass---without iterative search or access
to the executor's internal parameters.

The central question we address is: \emph{how few labeled items suffice for this
alignment to be reliable?}
We propose \textbf{$\epsilon$-Pareto pair selection}, which admits a training
pair only when one prompt variant strictly dominates the other on \emph{both}
F1$_\text{PASS}$ and F1$_\text{FAIL}$ by at least $\epsilon$, eliminating
ambiguous pairs where one class gains at the other's expense.
This 2D filter concentrates the gradient signal and raises the SNR of each
update.
The method operates in two layers: a \emph{measurement layer} that filters
preference pairs by 2D $\epsilon$-Pareto dominance to control label noise, and
an \emph{aggregation layer} that bundles pairs into mini-batches to achieve the
SNR threshold required for reliable gradient updates.
We derive a closed-form SNR expression as a function of pool size $N$ and batch
size $B$, and establish that $N{=}120$ labeled items are sufficient for robust
preference alignment whenever the seed prompt is strong ($\text{F1}_\text{FAIL}
\ge 0.59$)---a task-agnostic lower bound for practitioners, valid under the
conditions $\epsilon{=}0.02$, $B{=}48$, and a balanced evaluation pool.

We validate the approach on a real-world legal citation mischaracterisation task.
The seed prompt is the product of multiple SME annotation rounds evaluated
against a strong commercial LLM executor.
Starting from this high baseline, reformulated variants trained on $N{=}120$
items improve Macro-F1 by $+7.6\%$ relative to the seed on average and
$+14.8\%$ at best, with F1$_\text{FAIL}$ improving by $+17.6\%$ at best.
Since the task and data are proprietary, we report relative changes only;
absolute scores are withheld.
Applying the reformulator on top of a GEPA-optimised~\cite{gepa2025} seed yields
further gains, confirming that the method is complementary to existing APO
pipelines.

\noindent Our contributions are:
\textbf{(i)}~the $\epsilon$-Pareto dominance criterion for 2D preference pair
selection;
\textbf{(ii)}~a closed-form SNR analysis establishing $N{=}120$ as a sufficient
pool size for strong-prompt alignment, with the sufficiency boundary
characterised as a function of batch size $B$;
\textbf{(iii)}~preliminary but strong empirical results on a challenging
real-world legal task with a commercial LLM executor.

\section{Related Work}

\paragraph{Automatic prompt optimisation.}
APO methods improve prompts through search or feedback-driven rewriting in
discrete space.
APE~\cite{zhou2023large} samples prompt candidates from an LLM;
OPRO~\cite{yang2023large} treats the LLM itself as an optimiser;
ProTeGi~\cite{pryzant2023automatic} uses gradient-style textual feedback;
GEPA~\cite{gepa2025} applies population-based evolutionary search with execution
feedback.
These methods are designed for the weak-prompt regime and presuppose that
substantial headroom exists.
More importantly, none provides a principled bound on the number of labeled
evaluation items required---the central question of this paper.

\paragraph{Preference learning and prompt optimisation.}
Direct Preference Optimisation~\cite{rafailov2024dpo} and its reference-free
variant SimPO~\cite{meng2024simpo} train language models from ranked pairs
without explicit reward models.
Recent work applies preference signals to prompt optimisation:
SIPDO~\cite{2026SIPDO} constructs a closed-loop pipeline using synthetic
feedback.
These approaches focus on \emph{what} training objective to use; our work is
orthogonal, addressing \emph{how many} pairs are needed before the gradient
signal is reliable, and introducing the 2D $\epsilon$-Pareto filter to maximise
SNR per labeled item.

\paragraph{Sample efficiency and reward-model overoptimisation.}
\citet{gao2023scaling} show that reward model quality degrades under excessive
KL-divergence from the reference policy, establishing a saturation regime
familiar in RLHF.
Our SNR analysis complements this perspective from the data side: we characterise
the minimum evaluation pool size $N$ at which the preference signal clears the
noise floor set by finite-sample F1 variance, providing a closed-form lower bound
that is absent from prior APO work.

\section{Method}

\paragraph{System overview.}
We learn a seq2seq \emph{reformulator} $\pi_\theta$, initialised from
Qwen3-4B-Instruct, that maps a strong seed prompt to a target-LLM-preferred
variant in a single forward pass.
Training follows an offline preference learning pipeline:
(1)~generate $M$ candidate variants from $\pi_\theta$ for a given seed prompt;
(2)~evaluate each variant on a small task-specific pool of $N$ labeled items,
recording $(\text{F1}_\text{PASS}, \text{F1}_\text{FAIL})$;
(3)~apply $\epsilon$-Pareto dominance (\S\ref{sec:pareto}) to form preference
pairs;
(4)~fine-tune $\pi_\theta$ with SimPO~\cite{meng2024simpo} on the selected
pairs.
The remaining subsections establish that $N{=}120$ labeled items are sufficient
for this signal to be reliable under the stated conditions.

\paragraph{Strong prompt definition.}
We call a prompt \emph{strong} if its class-conditional F1 on the hard (FAIL)
class satisfies $\mu_{\text{FAIL}} \geq 2-\sqrt{2} \approx 0.59$.
This condition marks the boundary at which the per-item F1 variance provably
enters a low-variance regime (Appendix~\ref{app:variance_bound}), ensuring the
SNR guarantees of Table~\ref{tab:snr_pareto} hold.

\subsection{Multi-Dimensional $\epsilon$-Pareto Pair Selection}
\label{sec:pareto}

Each prompt variant $P_j$ is evaluated as a two-dimensional performance vector:
\begin{equation}
\mathbf{M}(P_j) = \begin{bmatrix} \text{F1}_{\text{PASS}}(P_j) \\ \text{F1}_{\text{FAIL}}(P_j) \end{bmatrix}
\end{equation}
$P_A \succ_{\epsilon} P_B$ ($A$ $\epsilon$-dominates $B$) if and only if:
\begin{equation}
\forall\, i \in \{\text{PASS},\text{FAIL}\}, \quad M_i(P_A) - M_i(P_B) \ge \epsilon
\label{eq:eps}
\end{equation}
Pairs failing this threshold in any dimension are statistically ambiguous and
pruned from the training corpus.

\subsection{The Measurement Layer: Joint Label Noise}

\paragraph{Discrete variance floor.}
Let $\mu_{\text{PASS}}$ and $\mu_{\text{FAIL}}$ denote the true
class-conditional F1 scores.
Since $\text{F1} \in [0,1]$ with mean $\mu$, the Bhatia--Davis inequality gives
$\text{Var}(\text{F1}) \leq \mu(1-\mu)$ exactly.
A tighter, asymptotic result follows from a Lagrange-optimised delta-method
analysis (Appendix~\ref{app:variance_bound}): the worst-case per-item variance
coefficient satisfies $\sigma^2_{\text{eff}} \leq \mu(1-\mu)$ for all
$\text{F1} = \mu \geq 2 - \sqrt{2} \approx 0.59$, a threshold met by both
classes throughout our legal-task experiments.
We therefore adopt the conservative ceiling:
\begin{align}
\sigma^2_{\text{PASS}} &= \mu_{\text{PASS}}(1-\mu_{\text{PASS}}) \\
\sigma^2_{\text{FAIL}} &= \mu_{\text{FAIL}}(1-\mu_{\text{FAIL}})
\end{align}
The F1 estimator variance for a single variant then scales as
$\sigma^2_{\text{class}}/n_{\text{class}}$, an $\mathcal{O}(1/n_{\text{class}})$
law.
Because we compare \emph{two} independent variants, the variance of their
difference doubles: $\sigma^2_{\text{diff,class}} =
2\sigma^2_{\text{class}}/n_{\text{class}}$ (see \S\,Bivariate Gaussian model
below).
This makes small evaluation pools viable when $n_{\text{fail}}$ is the
bottleneck, and all SNR values in Table~\ref{tab:snr_pareto} constitute
conservative lower bounds on the true batch SNR under the $\rho \le 0$ working
assumption (see \S\,Working assumption and robustness).

\paragraph{Bivariate Gaussian model.}
Each class F1 score is a smooth function of TP, FP, and FN counts---themselves
sums of independent per-item Bernoullis.
By the delta method, $\widehat{\text{F1}}_{\text{PASS}}$ and
$\widehat{\text{F1}}_{\text{FAIL}}$ are each asymptotically normal
($n_{\text{class}} \ge 30$).
Joint normality of the difference vector $\mathbf{D} = \mathbf{M}(P_A) -
\mathbf{M}(P_B)$ follows from the Cram\'{e}r--Wold theorem: because PASS and
FAIL metrics are computed from \emph{disjoint} item pools ($n_{\text{pass}}$ and
$n_{\text{fail}}$ respectively), $\Delta\text{F1}_{\text{PASS}} \perp
\Delta\text{F1}_{\text{FAIL}}$, so every scalar projection $a\,\Delta
\text{F1}_{\text{PASS}} + b\,\Delta\text{F1}_{\text{FAIL}}$ is a sum of $N$
independent approximately-normal terms and converges to a univariate normal by
the CLT.
The Cram\'{e}r--Wold theorem then guarantees $\mathbf{D}$ is jointly Bivariate
Normal with inter-class correlation $\rho \in [-1,1]$:
\begin{equation}
\mathbf{D} \sim \mathcal{BVN}\!\left(
  \boldsymbol{\mu}_D,\;
  \boldsymbol{\Sigma}_D
\right)
\end{equation}
with $\boldsymbol{\mu}_D = [\Delta_{\text{PASS}},\,\Delta_{\text{FAIL}}]^\top$
and $\boldsymbol{\Sigma}_D$ having diagonal
$(\sigma^2_{\text{diff,PASS}},\,\sigma^2_{\text{diff,FAIL}})$ and off-diagonal
$\rho\,\sigma_{\text{diff,PASS}}\,\sigma_{\text{diff,FAIL}}$, where $\rho\in
[-1,1]$ is the inter-class correlation.
The difference variances sum the independent estimator variances of $P_A$ and
$P_B$:
\begin{align}
\sigma^2_{\text{diff,PASS}} &= \frac{2\sigma^2_{\text{PASS}}}{n_{\text{pass}}}, \quad 
\sigma^2_{\text{diff,FAIL}} &= \frac{2\sigma^2_{\text{FAIL}}}{n_{\text{fail}}}
\end{align}

\paragraph{Joint label noise.}
The $\epsilon$-dominance filter in Eq.~\eqref{eq:eps} admits a pair only when
$D_{\text{PASS}} \ge \epsilon$ \emph{and} $D_{\text{FAIL}} \ge \epsilon$.
The label noise $\gamma_{\text{Pareto}}$ is the false-positive selection
rate---the probability that pure measurement noise drives both components above
$\epsilon$ when the true gap is zero:
\begin{equation}
\gamma_{\text{Pareto}} = \Phi_2\Bigl(-\frac{\epsilon}{\sigma_{\text{diff,PASS}}}, -\frac{\epsilon}{\sigma_{\text{diff,FAIL}}},\;
  \rho \Bigr)
\label{eq:gamma_pareto}
\end{equation}
where $\Phi_2(\cdot,\cdot,\rho)$ is the bivariate normal CDF.
Note that $\gamma_{\text{Pareto}}$ measures label noise, not the fraction of
candidate pairs that survive the filter; tightening $\epsilon$ reduces
$\gamma_{\text{Pareto}}$ (less label noise) but also reduces the survival rate
of genuine signal pairs---these are distinct quantities that trade off
differently with $\epsilon$ (see Table~\ref{tab:snr_pareto}, $\gamma_{\text{Pareto}}$
column).
On a competitive optimisation frontier, improving one class tends to hurt the
other ($\rho \le 0$).
Slepian's Theorem states that $\Phi_2(a,b,\rho)$ is non-decreasing in $\rho$,
so negative correlation \emph{tightens} the joint noise floor below the
independence product:
\begin{equation}
\gamma_{\text{Pareto}} \;\le\;
  \Phi\!\left(-\frac{\epsilon\sqrt{N}}{2\sigma_{\text{PASS}}}\right)
  \cdot\; \Phi\!\left(-\frac{\epsilon\sqrt{N}}{2\sigma_{\text{FAIL}}}\right)
\label{eq:slepian}
\end{equation}
where $n_{\text{pass}} = n_{\text{fail}} = N/2$ for a balanced evaluation pool.

\paragraph{Working assumption and robustness.}
The bound~\eqref{eq:slepian} invokes $\rho \le 0$, which we treat as an
\emph{empirically motivated working assumption} for late-stage prompt
optimisation.
Structurally, once a prompt is already strong ($\mu_{\text{FAIL}} \ge 0.59$),
any edit that raises $\text{F1}_{\text{FAIL}}$ (scarce hard-class capacity)
tends to reallocate model attention away from PASS examples, creating a negative
marginal trade-off.
This makes $\rho \le 0$ the plausible operating regime, though the argument is
capacity-based rather than geometrically guaranteed---it depends on the
executor's implicit attention allocation and does not follow from the entry
condition alone.
Early-stage prompts---where universal improvements still exist---tend to exhibit
$\rho > 0$, but the strong-prompt entry condition makes $\rho \le 0$ the natural
operating point.
We treat this as a working assumption and characterise robustness to violations
in Appendix~\ref{app:rho_robustness}: the framework degrades gracefully, and
Table~\ref{tab:rho_sensitivity} shows that the 2D filter dominates the 1D
scalar baseline at every value of $\rho$.

If $\rho > 0$ holds for a specific task, the bound~\eqref{eq:slepian} is overly
optimistic but the framework remains valid.
The absolute worst case is $\rho \to +1$, where the bivariate normal collapses
to $\Phi_2(a,b,1)=\Phi(\min(a,b))$; since $\sigma_{\text{PASS}}<
\sigma_{\text{FAIL}}$, the PASS marginal dominates:
\begin{equation}
  \gamma_{\text{Pareto}}^{\text{worst}}(N) \;=\; \Phi\!\left(-\frac{\epsilon\sqrt{N}}{2\sigma_{\text{PASS}}}\right)
  \label{eq:worst_case_rho}
\end{equation}
Setting $\mathrm{SNR}_{\min}=3$ and inverting yields a closed-form minimum pool
size for any $B$ (Appendix~\ref{app:rho_robustness}, Eq.~\eqref{eq:n_min}):
\begin{equation}
    \begin{split}
  \gamma^*(B) &= \frac{1 - 3/\!\sqrt{4B+9}}{2}, \\
  N_{\min}(B) &= \left\lceil\!\left(\frac{2\sigma_{\text{PASS}}\,\Phi^{-1}(1-\gamma^*(B))}{\epsilon}\right)^{\!2}\right\rceil
  \label{eq:n_min_formula}
  \end{split}
\end{equation}

At $B=48$, Eq.~\eqref{eq:n_min_formula} gives $N_{\min}=36$.
Our $N=120$ exceeds this by $3.3\times$, yielding $\mathrm{SNR}_{\min}=5.62$ at
$\rho\to+1$---firmly in the high-efficiency regime and $2.2\times$ the 1D scalar
baseline ($\mathrm{SNR}_{1\text{D}}\approx 2.60$).
Appendix~\ref{app:rho_robustness} tabulates $N_{\min}(B)$ across the full
operating envelope.

Note that $\gamma_{\text{Pareto}}$ is computed under the null hypothesis
($\boldsymbol{\Delta} = \mathbf{0}$) and is the false-positive selection rate,
not the posterior mislabeling rate among selected pairs.
Appendix~\ref{app:bsc_bound} shows via Bayes' theorem that, because
$P(\text{selected} \mid \boldsymbol{\Delta} \succ \mathbf{0}) \gg
\gamma_{\text{Pareto}}$, the denominator in the posterior expands dramatically
and the effective BSC error rate satisfies $\gamma_{\text{BSC}} \leq
\gamma_{\text{Pareto}}$ whenever the raw candidate pool contains a majority of
genuine improvements---a condition structurally enforced by the late-stage design.

\subsection{The Aggregation Layer: Batch SNR}

Each preference label is a Bernoulli trial with inversion rate
$\gamma_{\text{Pareto}}$, constituting a Binary Symmetric Channel with
$\mathrm{Signal} = 1 - 2\gamma_{\text{Pareto}}$ and $\mathrm{Noise} =
\sqrt{\gamma_{\text{Pareto}}(1-\gamma_{\text{Pareto}})}$.
Bundling $B$ pairs into a mini-batch compresses noise by $\sqrt{B}$
(Appendix~\ref{app:batch_independence}), giving batch $\mathrm{SNR}_{\text{batch}}
= \sqrt{B}\cdot(1-2\gamma_{\text{Pareto}})/\!\sqrt{\gamma_{\text{Pareto}}
(1-\gamma_{\text{Pareto}})}$.

\paragraph{Training objective.}
We optimise the SimPO objective~\cite{meng2024simpo}:
\begin{align}
r(y) &= \tfrac{1}{|y|}\log\pi_\theta(y\mid x) \nonumber \\
\mathcal{L} &= -\log\sigma\!\bigl(\beta\bigl(r(y_w)-r(y_l)\bigr)-\gamma_m\bigr)
\label{eq:simpo}
\end{align}
where $r(y)$ is the length-normalised log-reward, $\beta$ scales the reward, and
$\gamma_m>0$ is a target margin.
In the experiments reported here we substitute the hinge loss $\max(0,\,\gamma_m
- (\cdot))$ in place of the log-sigmoid; this yields sparser gradients and is a
likely contributor to the generation variance observed across reformulations
(Table~\ref{tab:combined_evaluation_results}).

\subsection{Operational Analysis}

At the operating point $N{=}120$, $B{=}48$, the Slepian bound gives
$\gamma_{\text{Pareto}} \approx 12.7\%$ and $\mathrm{SNR}_{\text{batch}} \approx
15.50$---well into the high-efficiency regime ($\ge 5$).
This holds across all viable pool sizes ($N \ge 60$, $n_{\text{class}} \ge 30$);
see Appendix~\ref{app:operational} for the full calculation and operating
envelope (Table~\ref{tab:snr_pareto}).

\paragraph{Convergence and over-optimisation.}
High SNR implies fast convergence: the preference boundary is sharp and
unambiguous, so the model locates it within a small number of gradient steps.
With $N{=}120$ and $B{=}48$, each epoch yields only $\lfloor 120/48 \rfloor = 2$
gradient updates, and empirically 2--3 epochs suffice for a stable,
well-converged model.
Beyond this point the model enters the over-optimisation regime described by
\citet{gao2023scaling}: it continues fitting residual structure in the curated
pairs---surface patterns, length biases, phrasing artefacts---rather than the
underlying task capability.
High SNR is therefore a double-edged property: it enables rapid, reliable
convergence, but equally demands early stopping to prevent reward hacking.
The result is higher peak performance at the cost of elevated generation
variance---a dynamic visible in the spread across v2 variants
(Table~\ref{tab:combined_evaluation_results}).

\section{Experiments}

\subsection{Setup}

\paragraph{Task and data.}
We evaluate on legal citation mischaracterisation: given an LLM-generated
response to a legal query, classify each cited source as correct (\textsc{pass})
or hallucinated/mischaracterised (\textsc{fail}).
The labeled corpus is SME-annotated and class-balanced; as the data are
proprietary, the full corpus and held-out split sizes are withheld.
The seed prompt was crafted by legal SMEs; $N{=}120$ training-domain items
(60 per class) form the evaluation pool for variant scoring.
Because the task is proprietary, all legal-task results are reported as
\emph{relative changes with respect to the seed prompt}; absolute scores are
withheld.

\paragraph{Reformulator.}
$\pi_\theta$ is initialised from Qwen3-4B-Instruct and fine-tuned with
SimPO~\cite{meng2024simpo} on $\epsilon$-Pareto pairs ($\epsilon{=}0.02$,
$B{=}48$, 2--3 epochs), yielding 10,791 training pairs from $M{=}200$ candidate
variants.

\paragraph{Baselines.}
We compare: (i) the \textbf{seed} prompt; (ii) \textbf{GEPA}~\cite{gepa2025},
an evolutionary APO method applied to the same seed; (iii) \textbf{v2}, our
reformulator applied to the GEPA-optimised output, testing whether gains are
complementary.
GEPA accuracy and F1$_\text{FAIL}$ are not reported as GEPA optimises for
Macro-F1 directly and does not expose per-class scores through its standard
evaluation pipeline; Macro-F1 is therefore the primary comparison metric for the
GEPA group.

\subsection{Results}

\begin{table}[t]
\small
\centering
\caption{Results on legal citation mischaracterisation, reported as relative
change (\%) with respect to the seed prompt; absolute scores are withheld
because the task is proprietary. \textbf{Bold}: best average in group.
v1: reformulator applied to seed; v2: reformulator applied to GEPA-optimised
prompt. GEPA accuracy and F1$_\text{FAIL}$ are not available
(see \S\,Baselines).}
\label{tab:combined_evaluation_results}
\begin{tabular}{lccc}
\toprule
\textbf{System} & $\boldsymbol{\Delta}$\textbf{Acc.} & $\boldsymbol{\Delta}$\textbf{Macro-F1} & $\boldsymbol{\Delta}\textbf{F1}_\textbf{FAIL}$ \\
\midrule
Seed (SME)         & ref.  & ref.   & ref.   \\
\quad + Ours v1.1  & $+$5.9  & $+$4.6  & $+$2.4  \\
\quad + Ours v1.2  & $+$3.0  & $+$1.9  & $-$0.5  \\
\quad + Ours v1.3  & $+$3.0  & $+$2.7  & $+$2.7  \\
\quad + Ours v1.4  & $+$5.9  & $+$4.6  & $+$2.4  \\
\quad + Ours avg   & $+$4.5  & \textbf{$+$3.5}  & \textbf{$+$1.7}  \\
\midrule
GEPA               & ---   & $+$7.3 & --- \\
\quad + Ours v2.1  & $+$14.7 & \textbf{$+$14.8} & \textbf{$+$17.6} \\
\quad + Ours v2.2  & $+$11.9 & $+$11.1 & $+$11.7 \\
\quad + Ours v2.3  & $0.0$   & $0.0$   & $0.0$   \\
\quad + Ours v2.4  & $+$5.9  & $+$4.6  & $+$2.4  \\
\quad + Ours avg   & $+$8.2  & \textbf{$+$7.6}  & \textbf{$+$7.9}  \\
\bottomrule
\end{tabular}
\end{table}

Table~\ref{tab:combined_evaluation_results} shows results under two conditions.

\paragraph{Reformulating the SME seed (v1).}
Our method raises average Macro-F1 by $+$3.5\% and F1$_\text{FAIL}$ by
$+$1.7\% relative to the seed, using only $N{=}120$ labeled items.
All four variants exceed the seed on Macro-F1, confirming that the
$\epsilon$-Pareto filter consistently selects upward-improving pairs even from a
strong starting point.

\paragraph{Reformulating the GEPA-optimised prompt (v2).}
Applying our reformulator to the GEPA output yields further substantial gains:
average Macro-F1 improves by $+$7.6\% over the seed (vs.\ $+$7.3\% for GEPA
alone, i.e.\ a $+$0.3\% relative gain over GEPA), and the best single variant
(v2.1) achieves $+$14.8\% Macro-F1 and $+$17.6\% F1$_\text{FAIL}$ relative to
the seed, the latter on the hard class.
This confirms that the method is complementary to evolutionary APO: GEPA
discovers a stronger operating point, and the reformulator then refines its
surface form to better align with the executor's preferences.

\paragraph{Variance across reformulations.}
Two of the four v2 variants (v2.3, v2.4) match or regress to the seed rather
than improving it, reflecting the stochasticity of the reformulator at inference.
This is an inherent property of single-forward-pass inference under stochastic
decoding: the reformulator samples from a distribution of reformulations rather
than producing a deterministic mapping.
While the average consistently exceeds GEPA, the tail risk of regression
motivates a lightweight reranking step---selecting the best of $k$ reformulations
by score on a small held-out pool---which we leave to future work.
Importantly, the over-optimisation dynamic described in \S\,Convergence and
over-optimisation predicts exactly this spread: high SNR enables fast convergence
to a strong peak, but also amplifies sensitivity to stochastic decoding noise at
inference time.

\section{Conclusion}

We have shown that improving an already-strong prompt is possible with as few as
$N{=}120$ labeled items, provided that preference pairs are selected via 2D
$\epsilon$-Pareto dominance.
The theoretical framework is task-agnostic: the closed-form SNR analysis
establishes $N{=}120$ as a sufficient pool size for any strong prompt
($\text{F1}_\text{FAIL} \ge 0.59$), with the sufficiency boundary characterised
as a function of batch size $B$ (Figure~\ref{fig:snr_boundary}).
The empirical validation, however, covers a single domain and task.
Applying the learned reformulator to a challenging real-world legal citation
mischaracterisation task---with an SME-crafted seed prompt and a commercial LLM
executor---yields substantial improvements over both the seed and a strong GEPA
baseline, with the best variant gaining $+$17.6\% relative to the seed on
F1$_\text{FAIL}$ (absolute legal-task scores are withheld as proprietary).

Key open questions include: whether the $\rho \le 0$ working assumption holds
empirically across diverse tasks and domains; how reformulation interacts with
iterative APO pipelines over multiple rounds; and whether lightweight reranking
of reformulated variants can reliably extract the best output and reduce
regression risk.
We hope the sample-size lower bound serves as a practical starting point for
practitioners deploying preference-based prompt optimisation in data-scarce
settings.

\section*{Acknowledgements}

\bibliography{anthology,custom}

\begin{thebibliography}{8}
\expandafter\ifx\csname natexlab\endcsname\relax\def\natexlab#1{#1}\fi

\bibitem[{Agrawal et~al.(2025)Agrawal, Tan, Soylu, Ziems, Khare, Opsahl-Ong,
  Singhvi, Shandilya, Ryan, Jiang, Potts, Sen, Dimakis, Stoica, Klein, Zaharia,
  and Khattab}]{gepa2025}
Lakshya~A. Agrawal, Shangyin Tan, Dilara Soylu, Noah Ziems, Rishi Khare, Krista
  Opsahl-Ong, Arnav Singhvi, Herumb Shandilya, Michael~J. Ryan, Meng Jiang,
  Christopher Potts, Koushik Sen, Alexandros~G. Dimakis, Ion Stoica, Dan Klein,
  Matei Zaharia, and Omar Khattab. 2025.
\newblock {GEPA}: Reflective prompt evolution can outperform reinforcement
  learning.
\newblock \emph{arXiv preprint arXiv:2507.19457}.

\bibitem[{Gao et~al.(2023)Gao, Biderman, Black, Golding, Hoppe, Foster, Phang,
  He, Thite, Nabeshima, Presser, and Leike}]{gao2023scaling}
Leo Gao, Stella Biderman, Sid Black, Laurence Golding, Travis Hoppe, Charles
  Foster, Jason Phang, Horace He, Anish Thite, Noa Nabeshima, Shantanu Presser,
  and Jan Leike. 2023.
\newblock \href {https://proceedings.mlr.press/v202/gao23h.html} {Scaling laws
  for reward model overoptimization}.
\newblock In \emph{Proceedings of the 40th International Conference on Machine
  Learning}, pages 10835--10866.

\bibitem[{Meng et~al.(2024)Meng, Xia, and Chen}]{meng2024simpo}
Yu~Meng, Mengzhou Xia, and Danqi Chen. 2024.
\newblock \href {http://arxiv.org/abs/2405.14734} {{SimPO}: Simple preference
  optimization with a reference-free reward}.
\newblock In \emph{Advances in Neural Information Processing Systems}.

\bibitem[{Pryzant et~al.(2023)Pryzant, Iter, Li, Lee, Zhu, and
  Zeng}]{pryzant2023automatic}
Reid Pryzant, Dan Iter, Jerry Li, Yin~Tat Lee, Chenguang Zhu, and Michael Zeng.
  2023.
\newblock \href {http://arxiv.org/abs/2305.03495} {Automatic prompt
  optimization with ``{G}radient descent'' and beam search}.

\bibitem[{Rafailov et~al.(2023)Rafailov, Sharma, Mitchell, Ermon, Manning, and
  Finn}]{rafailov2024dpo}
Rafael Rafailov, Archit Sharma, Eric Mitchell, Stefano Ermon, Christopher~D.
  Manning, and Chelsea Finn. 2023.
\newblock \href {http://arxiv.org/abs/2305.18290} {Direct preference
  optimization: Your language model is secretly a reward model}.
\newblock In \emph{Advances in Neural Information Processing Systems}.

\bibitem[{Yang et~al.(2023)Yang, Wang, Lu, Liu, Le, Zhou, and
  Chen}]{yang2023large}
Chengrun Yang, Xuezhi Wang, Yifeng Lu, Hanxiao Liu, Quoc~V. Le, Denny Zhou, and
  Xinyun Chen. 2023.
\newblock \href {http://arxiv.org/abs/2309.03409} {Large language models as
  optimizers}.

\bibitem[{Yu et~al.(2026)Yu, Yu, Zhang, Wei, Luo, and Wang}]{2026SIPDO}
Yaoning Yu, Ye~Yu, Peiyan Zhang, Kai Wei, Haojing Luo, and Haohan Wang. 2026.
\newblock \href {http://arxiv.org/abs/2505.19514} {{SIPDO}: Closed-loop prompt
  optimization via synthetic data feedback}.

\bibitem[{Zhou et~al.(2023)Zhou, Muresanu, Han, Paster, Pitis, Chan, and
  Ba}]{zhou2023large}
Yongchao Zhou, Andrei~Ioan Muresanu, Ziwen Han, Keiran Paster, Silviu Pitis,
  Harris Chan, and Jimmy Ba. 2023.
\newblock \href {http://arxiv.org/abs/2211.01910} {Large language models are
  human-level prompt engineers}.

\end{thebibliography}
\bibliographystyle{acl_natbib}

\appendix

\section{Operating Envelope}
\label{app:operational}

For a balanced evaluation pool of $N$ total items ($n_{\text{pass}} =
n_{\text{fail}} = N/2$) with $\epsilon{=}0.02$, $\sigma^2_{\text{PASS}}{=}0.05$,
$\sigma^2_{\text{FAIL}}{=}0.22$, the Slepian independence bound at $N{=}120$,
$B{=}48$ gives:
\begin{align}
\gamma_{\text{PASS}}
  &= \Phi\!\left(-\frac{0.02\sqrt{120}}{2\sqrt{0.05}}\right) \notag \\
  &= \Phi(-0.490) = 0.3121 \\[3pt]
\gamma_{\text{FAIL}}
  &= \Phi\!\left(-\frac{0.02\sqrt{120}}{2\sqrt{0.22}}\right) \notag \\
  &= \Phi(-0.234) = 0.4077 \\[3pt]
\gamma_{\text{Pareto}}
  &= 0.3121 \times 0.4077 = 0.1272 \;\; (12.72\%) \\[3pt]
\text{SNR}_{\text{batch}}
  &= \sqrt{48}\cdot\frac{1-2(0.1272)}{\sqrt{0.1272\times 0.8728}}
   \approx 15.50
\end{align}

Table~\ref{tab:snr_pareto} maps the full operating envelope across three
$\epsilon$ values.
\stagnant{Red}: stagnation ($<3$); \target{green}: sweet spot ($3$--$5$);
\highefficiency{blue}: high-efficiency ($\ge 5$); ${}^\dagger$ $n_{\text{class}}
< 30$: Gaussian approximation weakens.
Note that tightening $\epsilon$ lowers $\gamma_{\text{Pareto}}$ (less label
noise) but also reduces the fraction of genuine signal pairs that pass the
dominance filter; $\epsilon{=}0.02$ balances both.

\begin{table*}[!t]
\centering\small
\caption{$\text{SNR}_{\text{batch}}$ under 2D $\epsilon$-Pareto dominance for
  $\epsilon\in\{0.01,0.02,0.05\}$
  ($\sigma^2_{\text{PASS}}{=}0.05$, $\sigma^2_{\text{FAIL}}{=}0.22$,
  $n_{\text{pass}}{=}n_{\text{fail}}{=}N/2$).
  ${}^\dagger$ $n_{\text{class}} < 30$: Gaussian approximation weakens.
  $\gamma_{\text{Pareto}}$ is the false-positive selection rate (label noise),
  not the pair survival rate.}
\label{tab:snr_pareto}
\begin{tabular}{ccccccccccc}
\toprule
& & & \multicolumn{7}{c}{$\text{SNR}_{\text{batch}}$ by batch size $B$} & \\
\cmidrule(lr){4-10}
$\epsilon$ & $N$ & $n_{\text{class}}$ & $B=2$ & $B=4$ & $B=8$ & $B=16$ & $B=32$ & $B=48$ & $B=64$ & $\gamma_{\text{Pareto}}$ \\
\midrule
\multirow{10}{*}{$0.01$}
& 10$^\dagger$ &  5 & \stagnant{1.82} & \stagnant{2.57} & \target{3.64}        & \highefficiency{5.14}  & \highefficiency{7.28}  & \highefficiency{8.91}  & \highefficiency{10.29} & 23.0\% \\
& 20$^\dagger$ & 10 & \stagnant{1.90} & \stagnant{2.68} & \target{3.80}        & \highefficiency{5.37}  & \highefficiency{7.59}  & \highefficiency{9.30}  & \highefficiency{10.74} & 22.1\% \\
& 30$^\dagger$ & 15 & \stagnant{1.96} & \stagnant{2.77} & \target{3.92}        & \highefficiency{5.55}  & \highefficiency{7.84}  & \highefficiency{9.61}  & \highefficiency{11.09} & 21.5\% \\
& 45$^\dagger$ & 22 & \stagnant{2.04} & \stagnant{2.88} & \target{4.08}        & \highefficiency{5.77}  & \highefficiency{8.15}  & \highefficiency{9.99}  & \highefficiency{11.53} & 20.8\% \\
\cmidrule(lr){2-11}
& 60 & 30 & \stagnant{2.11} & \stagnant{2.98} & \target{4.21}        & \highefficiency{5.96}  & \highefficiency{8.42}  & \highefficiency{10.32} & \highefficiency{11.91} & 20.1\% \\
& 90 & 45 & \stagnant{2.22} & \target{3.14}   & \target{4.44}        & \highefficiency{6.28}  & \highefficiency{8.88}  & \highefficiency{10.88} & \highefficiency{12.56} & 19.1\% \\
&120 & 60 & \stagnant{2.32} & \target{3.28}   & \target{4.64}        & \highefficiency{6.56}  & \highefficiency{9.28}  & \highefficiency{11.37} & \highefficiency{13.13} & 18.3\% \\
&150 & 75 & \stagnant{2.41} & \target{3.41}   & \target{4.82}        & \highefficiency{6.82}  & \highefficiency{9.64}  & \highefficiency{11.81} & \highefficiency{13.64} & 17.6\% \\
&180 & 90 & \stagnant{2.49} & \target{3.53}   & \target{4.99}        & \highefficiency{7.05}  & \highefficiency{9.98}  & \highefficiency{12.22} & \highefficiency{14.11} & 16.9\% \\
&240 &120 & \stagnant{2.65} & \target{3.74}   & \highefficiency{5.29} & \highefficiency{7.49}  & \highefficiency{10.59} & \highefficiency{12.97} & \highefficiency{14.97} & 15.8\% \\
\midrule
\multirow{10}{*}{$0.02$}
& 10$^\dagger$ &  5 & \stagnant{2.01} & \stagnant{2.85} & \target{4.03}        & \highefficiency{5.70}  & \highefficiency{8.06}  & \highefficiency{9.87}  & \highefficiency{11.40} & 21.0\% \\
& 20$^\dagger$ & 10 & \stagnant{2.18} & \target{3.09}   & \target{4.37}        & \highefficiency{6.18}  & \highefficiency{8.74}  & \highefficiency{10.70} & \highefficiency{12.36} & 19.4\% \\
& 30$^\dagger$ & 15 & \stagnant{2.32} & \target{3.28}   & \target{4.64}        & \highefficiency{6.56}  & \highefficiency{9.28}  & \highefficiency{11.37} & \highefficiency{13.13} & 18.3\% \\
& 45$^\dagger$ & 22 & \stagnant{2.49} & \target{3.53}   & \target{4.99}        & \highefficiency{7.05}  & \highefficiency{9.98}  & \highefficiency{12.22} & \highefficiency{14.11} & 16.9\% \\
\cmidrule(lr){2-11}
& 60 & 30 & \stagnant{2.65} & \target{3.74}   & \highefficiency{5.29}  & \highefficiency{7.49}  & \highefficiency{10.59} & \highefficiency{12.97} & \highefficiency{14.97} & 15.8\% \\
& 90 & 45 & \stagnant{2.92} & \target{4.13}   & \highefficiency{5.84}  & \highefficiency{8.26}  & \highefficiency{11.67} & \highefficiency{14.30} & \highefficiency{16.51} & 14.1\% \\
&120 & 60 & \target{3.16}   & \target{4.47}   & \highefficiency{6.33}  & \highefficiency{8.95}  & \highefficiency{12.66} & \highefficiency{15.50} & \highefficiency{17.90} & 12.7\% \\
&150 & 75 & \target{3.39}   & \target{4.80}   & \highefficiency{6.79}  & \highefficiency{9.60}  & \highefficiency{13.58} & \highefficiency{16.63} & \highefficiency{19.21} & 11.6\% \\
&180 & 90 & \target{3.61}   & \highefficiency{5.11}  & \highefficiency{7.23}  & \highefficiency{10.22} & \highefficiency{14.46} & \highefficiency{17.70} & \highefficiency{20.44} & 10.6\% \\
&240 &120 & \target{4.04}   & \highefficiency{5.71}  & \highefficiency{8.07}  & \highefficiency{11.42} & \highefficiency{16.15} & \highefficiency{19.78} & \highefficiency{22.84} &  9.1\% \\
\midrule
\multirow{10}{*}{$0.05$}
& 10$^\dagger$ &  5 & \stagnant{2.67} & \target{3.78}         & \highefficiency{5.34}  & \highefficiency{7.55}  & \highefficiency{10.68} & \highefficiency{13.09} & \highefficiency{15.11} & 15.7\% \\
& 20$^\dagger$ & 10 & \target{3.20}   & \target{4.53}         & \highefficiency{6.41}  & \highefficiency{9.06}  & \highefficiency{12.81} & \highefficiency{15.69} & \highefficiency{18.12} & 12.5\% \\
& 30$^\dagger$ & 15 & \target{3.67}   & \highefficiency{5.19} & \highefficiency{7.34}  & \highefficiency{10.37} & \highefficiency{14.67} & \highefficiency{17.97} & \highefficiency{20.75} & 10.4\% \\
& 45$^\dagger$ & 22 & \target{4.32}   & \highefficiency{6.11} & \highefficiency{8.64}  & \highefficiency{12.22} & \highefficiency{17.28} & \highefficiency{21.17} & \highefficiency{24.44} &  8.2\% \\
\cmidrule(lr){2-11}
& 60 & 30 & \target{4.96}   & \highefficiency{7.01}  & \highefficiency{9.92}  & \highefficiency{14.03} & \highefficiency{19.84} & \highefficiency{24.30} & \highefficiency{28.05} &  6.6\% \\
& 90 & 45 & \highefficiency{6.27}  & \highefficiency{8.86}  & \highefficiency{12.53} & \highefficiency{17.72} & \highefficiency{25.07} & \highefficiency{30.70} & \highefficiency{35.45} &  4.4\% \\
&120 & 60 & \highefficiency{7.67}  & \highefficiency{10.85} & \highefficiency{15.35} & \highefficiency{21.70} & \highefficiency{30.69} & \highefficiency{37.59} & \highefficiency{43.41} &  3.1\% \\
&150 & 75 & \highefficiency{9.23}  & \highefficiency{13.05} & \highefficiency{18.45} & \highefficiency{26.10} & \highefficiency{36.91} & \highefficiency{45.20} & \highefficiency{52.19} &  2.2\% \\
&180 & 90 & \highefficiency{10.96} & \highefficiency{15.50} & \highefficiency{21.93} & \highefficiency{31.01} & \highefficiency{43.85} & \highefficiency{53.71} & \highefficiency{62.02} &  1.6\% \\
&240 &120 & \highefficiency{15.13} & \highefficiency{21.40} & \highefficiency{30.26} & \highefficiency{42.80} & \highefficiency{60.52} & \highefficiency{74.13} & \highefficiency{85.59} &  0.9\% \\
\bottomrule
\end{tabular}
\end{table*}

\section{Variance Bound for the F1 Estimator}
\label{app:variance_bound}

We derive the worst-case asymptotic per-item variance of the F1 estimator under
the balanced-pool assumption ($n_{\text{pass}} = n_{\text{fail}} = n$) and show
it is bounded above by $\mu(1-\mu)$ for all $\text{F1} = \mu \geq 2 - \sqrt{2}$.

\paragraph{Setup.}
Let $p = \text{TPR}$ (recall) and $q = \text{FPR}$, both $\in [0,1]$.
In a balanced pool:
\begin{equation}
\text{Precision} = \frac{p}{p+q}, \text{Recall} = p, \text{F1} = \frac{2p}{1+p+q}
\end{equation}
Since $\hat{p}$ and $\hat{q}$ are estimated from independent halves of the pool,
the delta method gives:
\begin{equation}
  \begin{split}
&\text{Var}\!\left(\widehat{\text{F1}}\right) \approx \frac{\sigma^2_{\text{eff}}}{n}, \\
&\sigma^2_{\text{eff}} = \frac{4\bigl[p(1-p)(1+q)^2 + q(1-q)p^2\bigr]}{(1+p+q)^4}
\label{eq:sigma_eff}
\end{split}
\end{equation}

\paragraph{Worst case over the constraint curve.}
For fixed $\mu$, the constraint $\text{F1}(p,q) = \mu$ gives $q =
p(2-\mu)/\mu - 1$, valid for $p \in [\mu/(2-\mu),\; \min(1,\, 2\mu/(2-\mu))]$
(from $q \ge 0$ and $q \le 1$ respectively).
Evaluating $\sigma^2_{\text{eff}}$ along this curve (verified numerically for
$\mu \in (0,1)$) shows the function is monotonically decreasing in $p$, so the
supremum is attained at the high-precision limit: $q \to 0$, $p \to R \equiv
\mu/(2-\mu)$.

\paragraph{Closed-form at the limit.}
Substituting $q = 0$, $p = R$, and $1 + p = 2/(2-\mu)$:
\begin{align}
\sigma^2_{\text{eff}}\Big|_{q \to 0}
  &= \frac{4R(1-R)}{(1+R)^4}
   = \frac{\mu(1-\mu)(2-\mu)^2}{2}
\label{eq:sigma_max}
\end{align}

\paragraph{Threshold.}
The bound $\sigma^2_{\text{eff}} \leq \mu(1-\mu)$ holds when:
\begin{equation}
\frac{(2-\mu)^2}{2} \leq 1
\;\;\Longleftrightarrow\;\;
\mu \geq 2 - \sqrt{2} \approx 0.586
\end{equation}
Equation~\eqref{eq:sigma_max} is tight (achieved at $q=0$), confirming that
$\sigma^2 = \mu(1-\mu)$ is a valid conservative ceiling for any classifier with
$\text{F1} \geq 0.59$.
Because both classes exceed this threshold for the seed prompt and all
reformulated variants in our experiments, the condition is satisfied, and every entry in Table~\ref{tab:snr_pareto} is a conservative lower
bound on the true $\text{SNR}_{\text{batch}}$.

\section{Conservative BSC Error Rate Bound}
\label{app:bsc_bound}

We show that the effective BSC error rate $\gamma_{\text{BSC}}$ among selected
training pairs satisfies $\gamma_{\text{BSC}} \leq \gamma_{\text{Pareto}}$,
making all reported $\text{SNR}_{\text{batch}}$ values conservative lower bounds.

\paragraph{Setup.}
Let the raw candidate pool decompose into two types, with $f_0 + f_+ = 1$:
\begin{itemize}
  \item \textbf{Signal pairs} ($\boldsymbol{\Delta} \succ \epsilon\mathbf{1}$,
    prior fraction $f_+$): $A$ genuinely dominates $B$; the label $A \succ B$
    is always correct. Error rate $\gamma_{\text{signal}} = 0$.
  \item \textbf{Null pairs} ($\boldsymbol{\Delta} = \mathbf{0}$, prior fraction
    $f_0$): no true difference; label direction is uninformative. Error rate
    $\gamma_{\text{null}} = \tfrac{1}{2}$.
\end{itemize}
Define the selection probabilities:
\begin{align}
\gamma_{\text{Pareto}} &= P(\text{selected} \mid \boldsymbol{\Delta}=\mathbf{0}), \\
\beta               &= P(\text{selected} \mid \boldsymbol{\Delta} \succ \epsilon\mathbf{1}), \quad \beta \gg \gamma_{\text{Pareto}}.
\end{align}

\paragraph{Bayesian posterior null fraction.}
By Bayes' theorem, the posterior probability that a selected pair is null is:
\begin{equation}
P(\boldsymbol{\Delta}{=}\mathbf{0} \mid \text{selected})
  = \frac{\gamma_{\text{Pareto}}\, f_0}{\gamma_{\text{Pareto}}\, f_0 + \beta\, f_+}
\label{eq:bayes_null}
\end{equation}
Because $\beta \gg \gamma_{\text{Pareto}}$, the denominator is dominated by
$\beta\, f_+$, collapsing the posterior to:
\begin{equation}
P(\boldsymbol{\Delta}{=}\mathbf{0} \mid \text{selected})
  \;\approx\; \frac{\gamma_{\text{Pareto}}}{\beta} \cdot \frac{f_0}{f_+}
  \;\ll\; \gamma_{\text{Pareto}}
\end{equation}

\paragraph{Effective BSC error rate.}
The training-set BSC error rate is:
\begin{equation}
  \begin{split}
\gamma_{\text{BSC}}
  &= \tfrac{1}{2}\cdot P(\boldsymbol{\Delta}{=}\mathbf{0} \mid \text{selected}) \\
  &= \frac{\gamma_{\text{Pareto}}\, f_0}{2\bigl(\gamma_{\text{Pareto}}\, f_0 + \beta\, f_+\bigr)}
\label{eq:gamma_bsc}
  \end{split}
\end{equation}

\paragraph{Sufficient condition for $\gamma_{\text{BSC}} \leq \gamma_{\text{Pareto}}$.}
Substituting Eq.~\eqref{eq:gamma_bsc} and simplifying:
\begin{equation}
\gamma_{\text{BSC}} \leq \gamma_{\text{Pareto}}
\;\;\Longleftrightarrow\;\;
\frac{f_0}{f_+} \leq \frac{2\beta}{1 - 2\gamma_{\text{Pareto}}}
\label{eq:suff_cond}
\end{equation}
At $\gamma_{\text{Pareto}} = 12.72\%$ and $\beta \approx 1$, the right-hand
side equals $2/0.746 \approx 2.68$, allowing up to $f_0 \leq 72.8\%$ null pairs
in the raw pool---a far more relaxed condition than any post-hoc threshold on the
filtered set.

\paragraph{Structural enforcement.}
The $\epsilon$-Pareto filter is itself the mechanism that satisfies
Eq.~\eqref{eq:suff_cond}.
Signal pairs clear the dominance boundary by definition ($\boldsymbol{\Delta}
\succ \epsilon\mathbf{1}$), so $\beta \to 1$ in the high-signal regime.
Null pairs are admitted only by chance at rate $\gamma_{\text{Pareto}} \approx
12.7\%$.
Since the $M$ variants are mutations of an elite seed (strong-prompt threshold
$\mu_{\text{FAIL}} \geq 0.59$), the raw pool contains a substantial majority of
genuine improvements, placing $f_0/f_+$ well below 2.68.
The reported $\text{SNR}_{\text{batch}}$ values are therefore conservative lower
bounds by design.

\begin{figure*}[!t]
\centering
\includegraphics[width=0.9\textwidth]{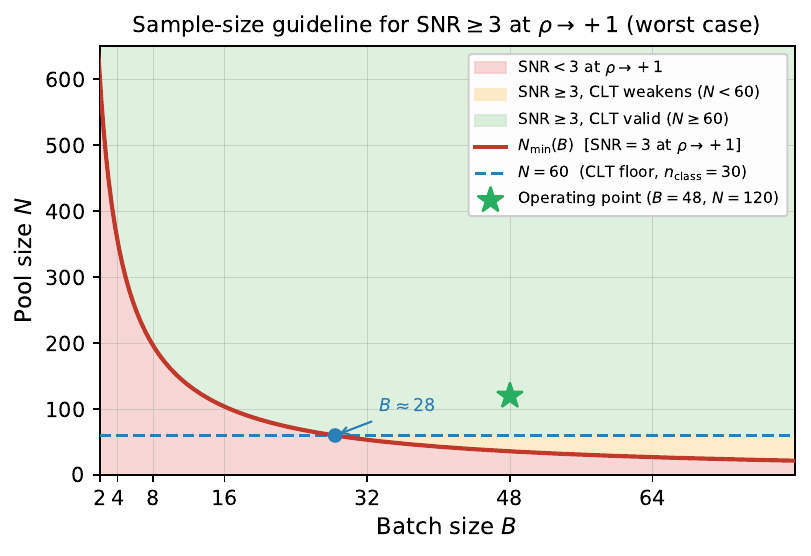}
\caption{$N_{\min}(B)$ boundary for $\mathrm{SNR}\ge 3$ at $\rho\to+1$
($\epsilon=0.02$, $\sigma^2_{\text{PASS}}=0.05$). The dashed line marks the CLT
floor $N=60$ ($n_{\text{class}}=30$). Star: operating point ($B=48$, $N=120$).}
\label{fig:snr_boundary}
\end{figure*}

\section{Within-Batch Pair Independence}
\label{app:batch_independence}

We justify the $\sqrt{B}$ noise-compression factor in the batch SNR formula by
establishing that within-batch gradient covariance is zero in expectation.

\paragraph{Exchangeability and non-overlapping pairs.}
Let $\varepsilon_j$ denote the measurement noise of variant $P_j$, i.e.\
$\varepsilon_j = \widehat{\text{F1}}(P_j) - \text{F1}(P_j)$.
All $M$ variants are mutations of a common seed prompt evaluated on the same
$N$-item pool, so their noise terms share a common between-variant correlation
$\rho_v$ (exchangeability).
For any two pairs $(A,B)$ and $(C,D)$ with all four variants distinct:
\begin{align}
\mathrm{Cov}(D_{AB},\, D_{CD})
  &= \mathrm{Cov}(\varepsilon_A - \varepsilon_B,\; \varepsilon_C - \varepsilon_D) \nonumber \\
  &= \rho_v - \rho_v - \rho_v + \rho_v \;=\; 0
\end{align}
The four cross-terms cancel exactly under exchangeability, regardless of $M$ or
$\rho_v$.

\paragraph{Overlapping pairs.}
When two pairs share a common variant (e.g.\ $A{=}C$), the residual covariance
is $\mathrm{Var}(\varepsilon_A) - \rho_v > 0$.
Among the 10{,}791 selected pairs drawn from $M$ variants, the fraction of pairs
sharing at least one variant is $O(1/M)$; with $M$ large this is a negligible
proportion of each batch.
The randomised-shuffling guarantee below ensures their contribution averages to
zero over the training run regardless.

\paragraph{Randomised shuffling.}
In practice the full set of selected pairs (10{,}791 pairs) is globally shuffled
before slicing into batches of $B{=}48$.
Because the balanced evaluation pool ($n_{\text{pass}}{=}n_{\text{fail}}{=}60$)
assigns equal difficulty weight to every pair, no systematic gradient bias exists.
Under random shuffling, any covariance between two specific pairs $i$ and $j$
averages to zero over the training run:
\begin{equation}
\mathbb{E}_{\text{batches}}\!\left[\mathrm{Cov}(\mathbf{g}_i, \mathbf{g}_j)\right] = 0, \quad i \neq j
\end{equation}
This is the standard guarantee of SGD with random shuffling.
Combined with the exchangeability result above, the $\sqrt{B}$
noise-compression factor holds exactly for non-overlapping pairs and in
expectation over the full training run for the residual overlapping-pair
covariance.

\section{Correlation Robustness and Sample-Size Guidelines}
\label{app:rho_robustness}

\paragraph{Worst-case noise floor.}
When $\rho\to+1$, $\Phi_2(a,b,1)=\Phi(\min(a,b))$.
Since $\sigma_{\text{PASS}}<\sigma_{\text{FAIL}}$, we have $Z_{\text{PASS}}>
Z_{\text{FAIL}}$ and therefore $-Z_{\text{PASS}}<-Z_{\text{FAIL}}$, so the PASS
marginal is the binding constraint:
\begin{equation}
  \gamma_{\text{Pareto}}^{\text{worst}}(N) = \Phi\!\left(-\frac{\epsilon\sqrt{N}}{2\sigma_{\text{PASS}}}\right)
\end{equation}

\paragraph{Minimum pool size for $\mathrm{SNR}\ge S$.}
Substituting the batch SNR formula and requiring $\mathrm{SNR}=S$:
\begin{equation}
  \sqrt{B}\cdot\frac{1-2\gamma^*}{\sqrt{\gamma^*(1-\gamma^*)}} = S
\end{equation}
Squaring both sides and collecting terms gives a quadratic in $\gamma^*$:
\begin{equation}
  \left(4+\frac{S^2}{B}\right){\gamma^*}^2 - \left(4+\frac{S^2}{B}\right)\gamma^* + 1 = 0
\end{equation}
Taking the root $\gamma^*<1/2$ and setting $S=3$ yields the closed form:
\begin{equation}
  \gamma^*(B) = \frac{1 - 3/\sqrt{4B+9}}{2}
  \label{eq:gamma_star}
\end{equation}
Inverting $\gamma^*=\Phi\!\left(-\epsilon\sqrt{N}/(2\sigma_{\text{PASS}})\right)$
gives the minimum pool size:
\begin{equation}
  \begin{split}
  N_{\min}(B) &= \left\lceil\left(\frac{2\sigma_{\text{PASS}}\,\Phi^{-1}(1-\gamma^*(B))}{\epsilon}\right)^{\!2}\right\rceil \\
  &= \left\lceil 500\,\bigl[\Phi^{-1}(1-\gamma^*(B))\bigr]^2 \right\rceil
  \label{eq:n_min}
  \end{split}
\end{equation}
where the pre-factor $500 = (2\sigma_{\text{PASS}}/\epsilon)^2 =
4\sigma^2_{\text{PASS}}/\epsilon^2$ evaluates to exactly 500 at
$\sigma^2_{\text{PASS}}=0.05$, $\epsilon=0.02$.

\paragraph{Guidelines.}
Figure~\ref{fig:snr_boundary} plots $N_{\min}(B)$ continuously.
Three regions are marked: \textcolor{red!40}{red} --- SNR$<3$ at $\rho\to+1$;
\textcolor{orange!40}{orange} --- SNR$\ge 3$ but CLT weakens ($N<60$);
\textcolor{green!30}{green} --- fully valid ($N\ge 60$, SNR$\ge 3$).
The two boundaries intersect at $B\approx 28$: for $B<28$ the SNR curve is the
binding constraint; for $B>28$ the CLT floor $N=60$ is binding.
Our operating point ($B=48$, $N=120$, star) lies comfortably in the fully valid
region.

\paragraph{Sensitivity summary ($N=120$, $B=48$).}
Table~\ref{tab:rho_sensitivity} fixes the operating point and varies $\rho$.

\begin{table}[t]
\centering\footnotesize
\setlength{\tabcolsep}{4pt}
\caption{$\gamma_{\text{Pareto}}$ and $\text{SNR}_{\text{batch}}$ vs.\ $\rho$
at $N=120$, $B=48$. $\gamma_{\text{Pareto}}$ is the false-positive selection
rate (label noise); SNR degrades gracefully as $\rho$ increases, and the 2D
filter dominates the 1D baseline at every $\rho$.}
\label{tab:rho_sensitivity}
\begin{tabular}{lccc}
\toprule
Setting & $\rho$ & $\gamma_{\text{Pareto}}$ & $\text{SNR}_{\text{batch}}$ \\
\midrule
2D Pareto (working assumption) & $\le 0$  & $\le 12.7\%$ & $\ge 15.50$ \\
2D Pareto ($\rho=+0.25$)       & $+0.25$  & $\approx 16.6\%$ & $\approx 12.47$ \\
2D Pareto (absolute worst)     & $\to +1$ & $31.2\%$     & $5.62$ \\
1D scalar baseline             & ---      & $40.8\%$     & $2.60$ \\
\bottomrule
\end{tabular}
\end{table}

The 2D filter dominates the 1D baseline at every $\rho$.
The $\rho\le 0$ working assumption is therefore a conservative default whose
relaxation degrades SNR smoothly rather than catastrophically.

\end{document}